\documentclass[10pt,twocolumn]{article}

\usepackage[letterpaper,textwidth=6.75in,textheight=9in,columnsep=0.25in]{geometry}
\usepackage[T1]{fontenc}
\usepackage{times}
\usepackage[scaled=0.92]{helvet}
\usepackage{microtype}
\usepackage{graphicx}
\graphicspath{{figures/}}
\usepackage[font=small,labelfont=bf]{caption}
\usepackage{subcaption}
\usepackage{booktabs}
\usepackage{multirow}
\usepackage{xcolor}
\usepackage{colortbl}
\usepackage{bm}
\usepackage[round]{natbib}

\usepackage{amsmath}
\usepackage{amssymb}
\usepackage{mathtools}
\usepackage{amsthm}
\usepackage{algorithm}
\usepackage{algorithmic}
\usepackage{tabularx}

\definecolor{ppoaccent}{HTML}{2F6FB5}   % blue of the @ in the title
\definecolor{citegreen}{rgb}{0,0.08,0.45}  % citations
\usepackage[colorlinks,allcolors=ppoaccent,citecolor=citegreen]{hyperref}

\usepackage[capitalize,noabbrev]{cleveref}

\hypersetup{pdftitle={PPATO: Whole-Body Trajectory Optimization with a Tracking-Policy Prior for Humanoid–Object Interaction}}

\newcommand{\method}{PPATO}

\newcolumntype{C}{>{\centering\arraybackslash}X} % for the tabularx

\begin{document}

% Title block across both columns. The outer braces are needed: a ] inside (as in
% \includegraphics[...]) would otherwise end the \twocolumn[...] argument.
\twocolumn[{%
  \centering
  \vspace*{-0.1in}
  % Title: Helvetica bold; the @ and the letters A, T it stands for in blue.
  % {\fontfamily{phv}\fontseries{b}\fontsize{14.4}{18}\selectfont
  %   PP\textcolor{ppoaccent}{@}O: Policy-Prior-\textcolor{ppoaccent}{A}nchored \textcolor{ppoaccent}{T}O
  %   for Humanoid--Object Interaction\par}
  {\fontfamily{phv}\fontseries{b}\fontsize{14.4}{18}\selectfont
    PP\textcolor{ppoaccent}{@}O: Whole-Body Trajectory Optimization with a Tracking-Policy \\ Prior for Humanoid–Object Interaction\par}
  \vskip 0.2in

  % Authors: * equal contribution.
  {\normalsize
    Wenxuan~Ma$^{1,2,3,*}$ \quad
    Jens~Beißwenger$^{1,3,*}$ \quad
    Anna~Manasyan$^{2,3,4}$ \quad
    Georg~Martius$^{2,3,4}$ \quad
    Wieland~Brendel$^{1,2,3}$\par}
  \vskip 0.08in
  {\small
    $^{1}$ELLIS Institute Tübingen \quad
    $^{2}$Max Planck Institute for Intelligent Systems \quad
    $^{3}$Tübingen AI Center \quad
    $^{4}$University of Tübingen\par}
  \vskip 0.04in
  {\small $^{*}$Equal contribution\par}

  % Figure 1 (teaser). Not a float, hence \captionof.
  \vspace*{0.2in}
  \includegraphics[width=\textwidth]{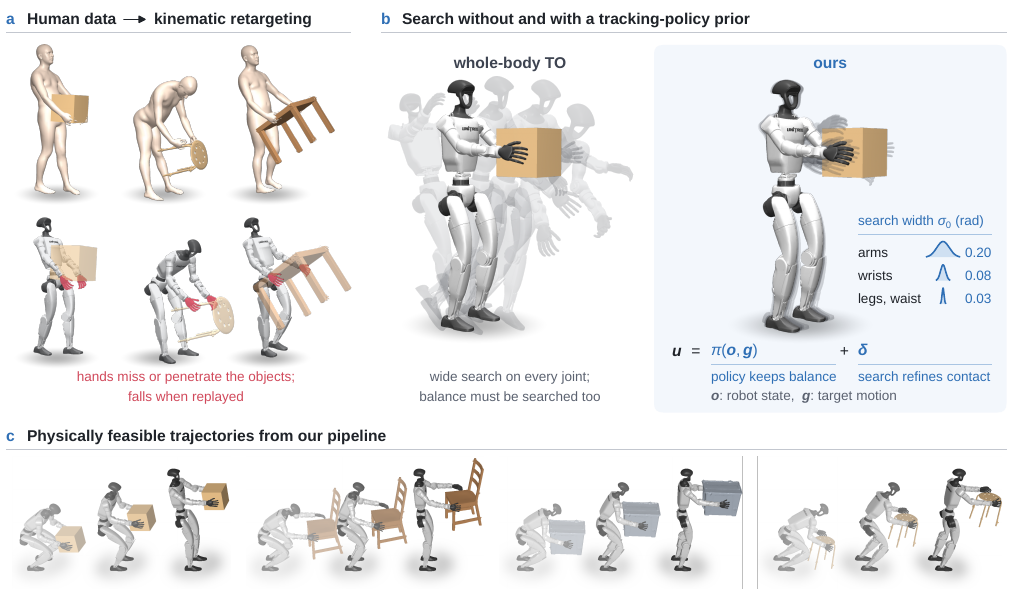}
  \captionof{figure}{\textbf{A tracking-policy prior turns human demonstrations into physically feasible humanoid loco-manipulation.}
\textbf{(a)}~Kinematic retargeting of human motion to a humanoid preserves the overall motion but not the physics: hands miss or penetrate the objects (red), and the robot falls when the motion is replayed.
\textbf{(b)}~Whole-body trajectory optimization (TO) must search widely over every joint to find balance and contact together. PPATO instead searches over residuals $\bm\delta$ around a tracking policy. The policy keeps the robot balanced, so the search can focus on refining contact, with the greatest exploration effort at the arms.
\textbf{(c)}~Our method turns kinematic references into physically feasible trajectories across a wide range of object interactions.}
  \label{fig:teaser}
  \vskip 0.25in
}]

\begin{abstract}
% One paragraph, ideally 4--6 sentences.
Physics-based retargeting of human motions provides dynamically feasible trajectories as high quality training data for general robot control, but retargeting whole-body motions that involve human-object interaction is difficult. Trajectory optimization, the main approach to this problem, has so far worked mostly on hand-only manipulation clips or full-body motions without objects. We present Policy-Prior-Anchored Trajectory Optimization (\method{}), which extends this success to whole-body manipulation by introducing a general locomotion-tracking policy into the optimization loop. This surprisingly simple addition provides a strong prior for whole-body optimization that shrinks the effective search space. It allows the solver to concentrate more on handling the objects rather than keeping balance and refining body posture. With \method{}, the retargeted motions achieve an 87.2\% success rate on OMOMO and halves the object tracking error of the strongest baseline. It is also 1.4$\times$ faster because it needs only half as many samples per iteration. Using these higher-quality retargeted motions, we train a multi-clip box-carrying policy that achieves an 89.1\% success rate in simulation. Together, these results establish \method{} as a scalable source of physically consistent whole-body interaction data, a key step towards general-purpose humanoid loco-manipulation policies.

\end{abstract}

\section{Introduction}
\label{sec:intro}
% \todo{motivation: human--object demonstrations as a data source for humanoid loco-manipulation}
% \todo{problem: kinematic references are not executable (penetration, no forces, falls)}
% \todo{existing refinement: sampling-based whole-body TO; search space and balance are the bottlenecks}
% \todo{insight: whole-body tracking policies already solve balance and body tracking, so use one as a prior}
% \todo{teaser figure: cost or success vs.\ samples, with and without the prior}

% \noindent Contributions:
% \begin{itemize}
% \item Whole-body tracking policy as a prior \textcolor{blue}{(in the loop)} for trajectory optimization.
% \item Physical-based retargeting with high success rate and efficiency.
% \item \textcolor{blue}{General} control policy learned from physically feasible trajectories.
% \item Real-world humanoid demonstration on whole-body control with object interaction.

%   \item \todo{formulation: whole-body TO in the residual space of a frozen tracking policy (closed-loop prior)}
%   \item \todo{evidence that the prior is what makes it work: falls, search efficiency, choice of prior}
%   \item \todo{benchmarks: OMOMO, HiPHI, OmniRetarget/DynaRetarget, rigid and dexterous hands}
%   \item \todo{the output is a controller: cross-simulator robustness and better data for RL}
%   \item An improvement on the Cross-Entropy Method for manipulation-related motions.
%   \item Flexible combination of general motion-tracking policies and trajectory optimization algorithms.
% \end{itemize}

% Figure 1 (teaser) is placed in the title block in main.tex, so that it is on page 1.

Human demonstrations are a natural source of training data for humanoid
loco-manipulation, but the recorded trojectory must be retargeted before a robot can use them. Kinematic retargeting~\citep{yang2025omniretarget} maps them to a robot, but the result cannot be executed as it is: hands pass through objects,
and nothing specifies the contact forces that would lift them. Physics-based retargeting repairs such motions with trajectory optimization in
simulation~\citep{pan2025spider,dhedin2026dynaretarget,liu2026grasp}. How hard this optimization is depends on what the motion asks of the robot. When the whole body interacts with an object, the optimizer has two jobs at once. It must make the robot handle the object, while keeping it balanced at all time. With the whole-body joints in the search space, it takes a huge effort to find a viable configuration that satisfies both.

Balance, however, is something learned policies have only recently learned to handle well~\citep{luo2025sonic,liao2026supermimic}. These general locomotion-tracking policies follow diverse human motions in closed
loop, although they know nothing about objects. Recent work plans around pretrained policies to reach task goals at test
time~\citep{zhang2026sumo,seo2026rgb}. We bring this idea to retargeting and make trajectory optimization more successful and efficient. The key motivation for our method is that the locomotion-tracking policy outputs well-balanced postures that provide a strong prior in the huge search space. Exploration around it shrinks the effective searching complexity. Specifically, \method{} runs a pretrained tracking policy inside every simulated rollout and optimizes
only offsets to its joint targets. The policy prior keeps the robot upright and moving along the reference, so the search can concentrate on arm and hand positions that solve the contact with the object. As a consequence, we increase the exploration strength for the upper-body while reduce it for the legs and waist, yielding an object-prioitized search.

By combining the policy prior and the refined trajectory optimization method, \method{} outperforms existing physics-based retargeting in terms of higher success rate, smaller object-tracking error and faster speed. On 312 box-carrying clips from OMOMO~\citep{li2023omomo}, \method{} succeeds on 87.2\%,
compared with 82.7\% from DynaRetarget and it is 1.4$\times$ faster under fair comparison. On 77 clips from
HiPHI~\citep{ji2026hiphi} across 40 objects, our method is 6.5\% ahead in success rate, and tracks the object two times more closely. We further show that the retargeted motions are also better
training data towards a general whole-body loco-manipulation policy: a single policy jointly trained on eight \method{} clips reaches 89.1\% success in simulation, compared with 55.2\% when trained on kinematic retargeted reference.

In summary, we provide:
\begin{itemize}
\item \textbf{A tracking policy as a prior for trajectory optimization.} We
  formulate physics-based retargeting as a search over offsets to a frozen whole-body tracking policy that runs in the loop of every rollout.
\item \textbf{A fast and scalable data engine.} \method{} turns human demonstrations into physically feasible humanoid trajectories at about seven seconds per second of motion, reusing the same prior across clips and objects.
\item \textbf{A general control policy.} We train a single policy on the resulting trajectories that tracks multiple object-interaction motions in closed loop.
\end{itemize}

\section{Related Work}
\label{sec:related}

% \subsection{Kinematic and physics-based motion retargeting}
% \todo{OmniRetarget; DynaRetarget, SPIDER, GRASP, EMBODY; direct dynamic retargeting}

% \subsection{Sampling-based TO and MPC with learned policies}
% \todo{Sumo, RGB, Residual-MPPI, ProxPI: policy in the loop for online task MPC; our difference}

% \subsection{Residuals on whole-body tracking policies}
% \todo{ResMimic, Art2Sim, residual adapters on SONIC: learned, amortised residuals vs.\ per-clip search}

% \subsection{Physics-based human--object interaction in graphics}
% \todo{PhysHOI, InterMimic, ManipTrans, DexMachina}

\paragraph{Kinematic and physics-based motion retargeting.}
Kinematic methods such as OmniRetarget~\citep{yang2025omniretarget} preserve the
contacts between robot, object and terrain, but do not model forces.
Physics-based methods optimize controls in simulation.
SPIDER~\citep{pan2025spider} guides a sampling-based search with virtual contact
constraints, DynaRetarget~\citep{dhedin2026dynaretarget} extends the planning
horizon step by step to the full motion, GRASP~\citep{liu2026grasp} recovers
gradients from past rollouts, and direct dynamic
retargeting~\citep{roux2026ddr} tracks human keypoints without an intermediate
kinematic solution. In all of these, the optimizer itself has to keep a humanoid
balanced. EMBODY~\citep{taouil2026embody} reduces this burden by optimizing
floating hands before the whole body. \method{} instead leaves balance to a pretrained
policy.
\paragraph{Sampling-based planning guided by pretrained policies.}
Several methods plan around a pretrained policy at run time.
Residual-MPPI~\citep{wang2024residualmppi} adapts a policy to new objectives,
and RGB~\citep{seo2026rgb} samples joint targets around the output of a walking
policy. ProxPI~\citep{im2026proxpi} shows that re-centering the search on the policy
at every update discards earlier corrections, which hurts when the policy is out of
distribution. \method{} avoids this by carrying its offsets over from one plan to the
next. Closest to our work is Sumo~\citep{zhang2026sumo}, which also simulates the
policy inside every rollout and shows that this stabilizes the robot and shrinks
the search space. These methods solve online control tasks, and Sumo searches over
high-level policy commands. \method{} refines human demonstrations offline and searches
over offsets to individual joint targets.
\paragraph{Learning residual policies on top of whole-body motion trackers.}
ResMimic~\citep{zhao2025resmimic} and Art2Sim~\citep{ye2026art2sim} train residual
policies on top of a pretrained tracker to add object interaction, and Perceptive
SONIC~\citep{zhuang2026perceptivesonic} does the same for terrain on top of
SONIC~\citep{luo2025sonic}. These residuals are learned with reinforcement learning
and are cheap to evaluate once trained. \method{} searches for the residual of each clip
separately. This costs compute for every clip, but needs no training on the object.
% \paragraph{Learning human--object interaction in simulation.}
% PhysHOI~\citep{wang2023physhoi} imitates human--object interactions with a reward on
% the contact graph, and InterMimic~\citep{xu2025intermimic} distills policies trained
% on imperfect motion capture into a single one. For dexterous hands,
% ManipTrans~\citep{li2025maniptrans} learns a residual on top of a hand-motion
% imitator, and DexMachina~\citep{mandi2025dexmachina} assists the object with virtual
% forces that fade during training. These methods learn a policy to obtain physically
% valid motion. \method{} produces such motion before any policy is trained on the object,
% and the result can serve as reference motion for learning.

\section{Problem Formulation}
\label{sec:problem}
% \todo{kinematic retargeting from human motion}

% \todo{trajectory optimization (on top of kinematic retargeting)}

% \todo{whole-body TO objective and why it is hard in manipulation-related clips}
\paragraph{From human motion to physically feasible robot trajectories.}
Given a motion-capture recording of a person as input, the kinematic
retargeting~\citep{yang2025omniretarget} maps such a recording to a humanoid robot.
% with $n_u$ actuated joints. 
It returns a \emph{kinematic reference} $\bm{g}_{0:T}$ with each frame $\bm{g}_t$ specifies the robot joint positions and object pose.

% frames
% \begin{equation}
%   \bm{g}_t = \big(\bar{\bm{q}}_t,\; \bar{\bm{T}}_t\big),
%   \label{eq:reference}
% \end{equation}
% where $\bar{\bm{q}}_t$ collects the pose of the floating base and the joint angles
% $\bar{\bm{\theta}}_t \in \mathbb{R}^{n_u}$, and $\bar{\bm{T}}_t \in SE(3)$ is the pose of the object. 

% Each frame solves a geometric problem: it preserves the spatial relations between body,
% object and ground under joint limits and non-penetration constraints. The reference therefore
% specifies where robot and object should be, but not which forces bring them there. Nothing
% ensures that the robot can keep its balance along $\bar{\bm{q}}_{0:T}$, and the object follows
% $\bar{\bm{T}}_{0:T}$ because the person moved it, not because the hands of the robot act on it.
% Replayed as joint targets in a physics simulator, a kinematic reference typically ends with the
% object left behind or with the robot on the floor.

% \paragraph{Trajectory optimization on top of the reference.}
Physics-based refinement turns the kinematic reference into a trajectory that the robot can successfully execute in simulation. Let
$\bm{x}_t$ be the simulator state, i.e., the generalized positions and velocities of robot and
object, and let the control $\bm{u}_t \in \mathbb{R}^{n_u}$ be the position targets of the
joint-level PD controllers. With the simulator step $\bm{x}_{t+1} = f(\bm{x}_t, \bm{u}_t)$,
refinement is the trajectory optimization problem
\begin{equation}
  \min_{\bm{u}_{0:T-1}} \; \sum_{t=1}^{T} \ell(\bm{x}_t, \bm{g}_t)
  \quad \text{s.t.} \quad \bm{x}_{t+1} = f(\bm{x}_t, \bm{u}_t),
  \label{eq:to}
\end{equation}
started from the first frame of the reference, where $\ell$ penalizes the deviation of the simulated robot and object from the reference. Recent methods solve it by sampling-based search algorithm~\citep{pan2025spider,dhedin2026dynaretarget}, but they face challenges when cost functions include objects. 

% Since $f$ makes and breaks contacts, the problem
% is non-smooth, and recent methods solve it by sampling in massively parallel
% simulators~\citep{pan2025spider,dhedin2026dynaretarget,liu2026grasp}: they draw many candidate
% control sequences, simulate them, and move the sampling distribution toward the candidates of
% lowest cost. The controls are searched directly. A common parametrization, which also defines
% our baseline without a prior, expresses them as corrections $\bm{\delta}_t$ to the reference
% joint angles,
% \begin{equation}
%   \bm{u}_t = \operatorname{clamp}\!\big(\bar{\bm{\theta}}_{t+1} + \bm{\delta}_t\big),
%   \label{eq:direct}
% \end{equation}
% where $\operatorname{clamp}$ limits the targets to the actuator range. The solution is an
% open-loop control sequence.

\paragraph{The challenges for optimizing the whole-body objective with manipulation.}
For a humanoid that handles an object, the cost has to cover the whole body and the object at
once,
\begin{equation}
  \ell = \ell_{\mathrm{body}} + \ell_{\mathrm{obj}} + \ell_{\mathrm{int}},
  \label{eq:wb-cost}
\end{equation}
where $\ell_{\mathrm{body}}$ keeps the robot on the reference body motion, $\ell_{\mathrm{obj}}$
keeps the object on its reference pose, and $\ell_{\mathrm{int}}$ shapes the interaction between
the hands and the object. Two properties make it hard to minimize by sampling.
% A common parametrization expresses them as corrections $\bm{\delta}_t$ to the reference
% joint angles,
% \begin{equation}
%   \bm{u}_t = \operatorname{clamp}\!\big(\bar{\bm{\theta}}_{t+1} + \bm{\delta}_t\big),
%   \label{eq:direct}
% \end{equation}
% where $\operatorname{clamp}$ limits the targets to the actuator range.

\begin{itemize}
\item \textbf{The search space is huge.} All joints are optimized together, 29 actuators on the G1 with rigid hands and 41 with Inspire hands, and every knot of the plan holds one target for each of them. A sampler makes slow progress in a space of this size.

\item \textbf{Effort goes into not falling and overlooks manipulation.} A humanoid is easy to tip over. A plan that is slightly off at the legs or the waist ends on the floor, and such a rollout says nothing useful about the grasp. The optimizer therefore has to secure balance first, and many of its samples and cost terms serve that, before it can attend to the object.
\end{itemize}

\section{Method}
\label{sec:method}

\begin{figure*}[t]
  \centering
  \includegraphics[width=\linewidth]{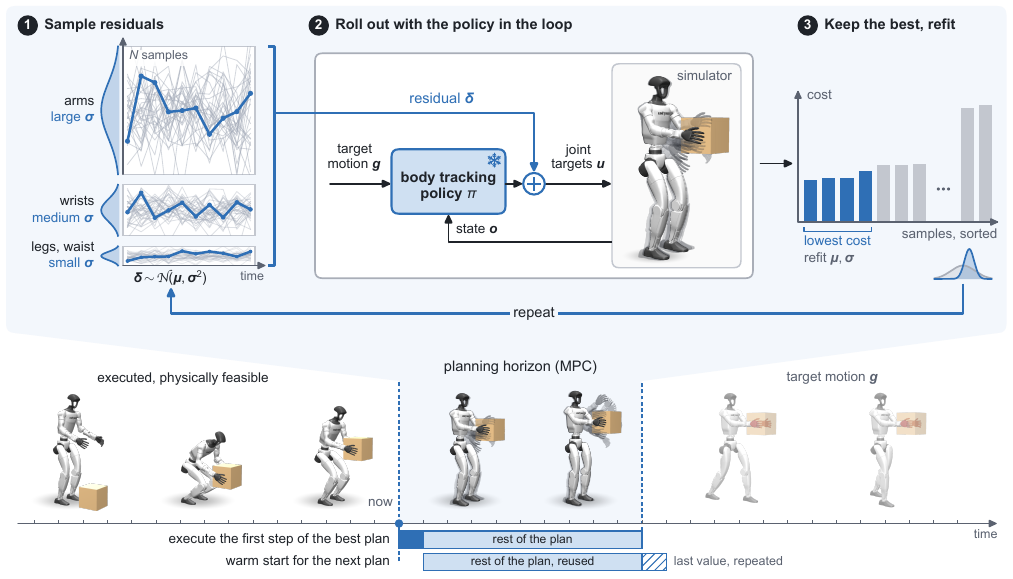}
  \caption{\textbf{Overview of PPATO.} At every replanning step, PPATO searches over a short planning horizon of the target motion $\boldsymbol{g}$ in three stages. (1)~Sample residuals: it draws residual sequences over the horizon, with different standard deviation for each joint group, so that the search mainly explores the joints that manipulate the object.
(2)~Roll out with the policy in the loop: each sample is simulated with the frozen body tracking policy, and the residual is added to its output to give the joint targets.
(3)~Update the sampling distrubtion: the rollouts are sorted by cost, and $\boldsymbol{\mu}$ and
$\boldsymbol{\sigma}$ are refit to the lowest-cost samples.
\textbf{Bottom:} Only the first step of the best plan is executed. The rest of the plan is shifted forward and warm-starts the search at the next step.}
\vspace*{-0.2in}
  \label{fig:method_lite}
\end{figure*}
\vspace*{-0.1in}

\method{} makes a simple modification on the sampling-based method. It adds a pretrained whole-body tracking policy that keeps the robot on the reference body motion (Section~\ref{sec:prior}), so that the optimizer only has to find residual corrections to the commands of the policy, with a sampling distribution and a cost that are centered on the object (Section~\ref{sec:search}). A receding horizon extends the search to clips of any length (Section~\ref{sec:mpc}), and the refined motions finally serve as references for training a single loco-manipulation policy (Section~\ref{sec:rl}).

\subsection{Whole-body tracking policy as a prior}
\label{sec:prior}
% \todo{connect to the previous section. Introduce the motivation behind adding a motion-tracking policy. Explain how it address the challenges mentioned in the previous section}
% \todo{introduce the residual parametrization and compare with the search without policy prior}
% The common origin of the two difficulties of Section~\ref{sec:problem} also points to their remedy: the part of the problem that inflates the search space and consumes the samples, moving the whole body without falling, is the part that depends least on the clip. Staying upright while following a reference body motion is one skill, and general motion-tracking policies now provide it~\citep{TRACKER}. 

With recent progress in the field, a whole-body tracking policy is easy to train and robust to deploy. 
The policy $\pi$ is trained once, with reinforcement learning on robot motion without objects. At every control step it maps an observation $\bm{o}_t$ (a short history of joint positions and velocities, base angular velocity, gravity direction and previous
actions) and the upcoming frames of the reference to joint position targets, and it tracks body motions outside its training set. 

% The policy knows nothing about objects. Run alone on a manipulation clip, it follows the body motion and leaves the object behind (Section~\ref{sec:exp-prior}), so it cannot replace the optimizer. It can, however, complement it: the policy supplies what sampling finds expensive and lacks only what sampling is good at finding.

Our key insight is that such a policy addresses both difficulties mentioned above, when it is used to provide a strong prior for the sampling-based method. Firstly, the search space effectively shrinks, because the commands of the policy already realize the body motion: the sampler no longer explores how to move the whole body, only how to correct it, and the corrections are substantial at the arms and hands alone, where contact with the object is decided (Section~\ref{sec:search}). Secondly, balance no longer has to be discovered. A rollout that stays near the commands of the policy stays upright,
and the policy reacts when the object or a correction disturbs the robot, so every sample is informative about the object, and balance is maintained by feedback instead of by cost weights and leg samples.

Concretely, we keep the policy frozen and add a residual to its output,
\begin{equation}
  \bm{u}_t = \mathrm{clamp}\big(\pi(\bm{o}_t, \bm{g}_t) + \bm{\delta}_t\big)
  \label{eq:residual}
\end{equation}
% Compared with the direct search of Eq.~\eqref{eq:direct}, only the nominal command has changed, from the reference joint angles to the output of the policy. 
The search over the residual space around the policy prior is generally a much easier problem. On one hand, the origin of the search space moves from an infeasible point to a feasible one. On the other hand, the residual is asked only for what the prior lacks, which is the correct contact with the object.
% feasible one: $\bm{\delta} = \bm{0}$ in Eq.~\eqref{eq:direct} replays the kinematic reference,
% whereas $\bm{\delta} = \bm{0}$ in Eq.~\eqref{eq:residual} is a balanced rollout that already
% tracks the body. The nominal command further depends on the state, so the same residual produces
% different commands in different rollouts, as the policy responds to what the residual and the
% object do to the robot. The search is therefore over closed-loop behaviors, and its result is a
% feedback controller, the pair $(\pi, \bm{\delta}_{0:T-1})$, instead of an open-loop control
% sequence. Finally, the residual is asked only for what the prior lacks. We bound it by
% $\pm\bm{b}$, so that it corrects the command of the policy without replacing it, and the previous
% action that the policy observes is the one that corresponds to the executed command
% $\bm{u}_{t-1}$, residual included.

% \todo{tracking policy $\pi(\bm{o}, \bm{g})$ (SuperMimic / $\nabla$-PO): training, inputs, no objects}
% \todo{what kind of prior: closed-loop dynamics prior / reparametrisation, not a warm start or a cost term}

\subsection{Object-prioritized residual search}
% \todo{explain how the introduction of the prior decompose the task and enables a shift towards object}
% \todo{describe the modification detail using formula and comparison}
\label{sec:search}

With the policy in the optimization loop, the task decomposes: the policy is responsible for the body, and the residual is responsible for the object. We leverage this decomposition to redirect the two resources of a sampling-based search, its samples and its cost, toward the object.

Residuals are drawn from a diagonal Gaussian whose initial standard deviation $\bm{\sigma}_0$ and bound $\bm{b}$ are set per joint group. Without the prior, the direct search needs wide sampling at the legs and the waist, because that is where balance has to be found. With the prior we reduce their standard deviation from
$0.10$ to $0.03$\,rad. Note that we still keep a small residual so that the search corrects the slow drift of the base, whose position the policy does not observe. In the opposite direction, we widen the
sampling of shoulders and elbows from $0.08$ to $0.20$\,rad and their bound from $0.6$ to $1.5$\,rad, so that the hands may depart from the kinematic reference as far as a firm grasp requires. This is how the search space shrinks in practice. The legs and the waist, $15$ of the
$29$ joints of the G1 humanoid, are sampled in a narrow band around the command of the policy, and the search explores essentially the directions that move the hands.
% Leaving the legs and the waist entirely to the policy, i.e., searching the $14$ arm joints only, is already sufficient to refine most clips (Section~\ref{sec:exp-prior}).

The cost follows the same logic. A sampled plan $\bm{k}$, the knots of the residual over the planning horizon (Section~\ref{sec:mpc}), is scored on its rollout of $n$ control steps by
\begin{equation}
  \begin{aligned}
    J(\bm{k}) = \frac{1}{n} \sum_{s=1}^{n} \Big[
      & \lambda_s \big( w_{\mathrm{o}}\, \ell^{\mathrm{obj}}_s + w_{\mathrm{r}}\, \ell^{\mathrm{rel}}_s
        + w_{\mathrm{b}}\, \ell^{\mathrm{body}}_s \big) \\
      & + w_{\mathrm{h}}\, \ell^{\mathrm{hand}}_s - w_{\mathrm{g}}\, \rho^{\mathrm{grip}}_s \Big]
      + R(\bm{k}),
  \end{aligned}
  \label{eq:cost}
\end{equation}
with the per-step terms and the regularizer
\begin{equation}
  \begin{aligned}
    \ell^{\mathrm{obj}}_s &= \frac{1}{P} \sum_{j=1}^{P} \big\| \bm{y}_j - \bar{\bm{y}}_j \big\|, \\
    \ell^{\mathrm{rel}}_s &= \frac{\sum_i m_i \, \big\| \bm{R}_{\mathrm{o}}^{\top} (\bm{z}_i - \bm{p}_{\mathrm{o}})
      - \bar{\bm{r}}_i \big\|}{\max\!\big(\sum_i m_i,\, 1\big)}, \\
    \rho^{\mathrm{grip}}_s &= \sum_{e \in \{\mathrm{L}, \mathrm{R}\}} \bar{c}_e \, \frac{\min(F_e, \bar{F})}{\bar{F}}, \\
     R(\bm{k}) &= \frac{1}{H} \sum_{h=1}^{H} \Big( w_u \big\| \tilde{\bm{k}}_h \big\|^2
      + w_{\Delta} \big\| \tilde{\bm{k}}_h - \tilde{\bm{k}}_{h-1} \big\|^2 \Big).
  \end{aligned}
  \label{eq:cost-terms}
\end{equation}
Here $\bm{y}_j$ are $P = 64$ points on the surface of the object, $\bm{z}_i$ are points on the
hands, and $(\bm{p}_{\mathrm{o}}, \bm{R}_{\mathrm{o}})$ is the simulated pose of the object;
$\bar{\bm{r}}_i$ is the reference position of hand point $i$ in the object frame, and
$m_i \in \{0, 1\}$ selects the points that lie within $4$\,cm of the object in the reference and
belong to a hand that is in contact there. $\bar{c}_e$ is the contact flag of hand $e$ in the
reference and $F_e$ the net contact force between that hand and the object, saturated at
$\bar{F}$. The remaining terms $\ell^{\mathrm{hand}}_s$ and $\ell^{\mathrm{body}}_s$ are the mean
distances of the hand points and of eleven body points (pelvis, torso, knees, feet and elbows) to
their references. The last step of the rollout is emphasized with $\lambda_n = 5$, and
$\lambda_s = 1$ otherwise; $\tilde{\bm{k}}_h$ are the knots scaled by the initial sampling std $\bm{\sigma}_0$.
% $\oslash$ denotes element-wise division.

% \subsection{Residual parametrisation}
% \begin{equation}
%   \bm{u}_t = \mathrm{clamp}\big(\pi(\bm{o}_t, \bm{g}_t) + \bm{\delta}_t\big)
%   \label{eq:residual}
% \end{equation}
% \todo{piecewise-linear knots; per-group sampling std and bounds (arms, wrists, legs and waist, fingers)}

% \subsection{Cost}
% \todo{object, body, hand and object-frame hand terms; contact-force (grip, squeeze) rewards; regularisers}

\subsection{Receding-horizon optimization}
\label{sec:mpc}

% \todo{describe the algorithm using simple terms. Mention that we follow spider to run the receding-horizon optimization to solve long clips}
Manipulation clips last from several seconds to minutes. That means hundreds to thousands of control steps, and optimizing the residuals of a whole clip at once would bring back a search space that is too large to sample.
Following SPIDER~\citep{pan2025spider}, we therefore optimize in a receding horizon instead of extending the horizon to the full clip. At time $t$ the optimizer plans the residual only for the
next $H$ knots, which are $0.1$\,s apart and linearly interpolated to the control rate. After the optimization, it executes
the first $c$ of them, and plans again from the state that the robot has reached. Each plan is found with the cross-entropy method~\citep{rubinstein1999cem}: $N$ knot sequences are drawn
around the current mean and clamped to $\pm\bm{b}$, all of them are rolled out in parallel from
the current state with the policy in the loop (Eq.~\eqref{eq:residual}), and mean and standard
deviation are refit to the $N_e$ rollouts of lowest cost. 
After $I$ iterations, the first $c$ knots of the best plan are executed on the
actual state, again with the policy in the loop, and the best plan, shifted by $c$ knots, becomes the initial mean of the next search.

% Three details make this short search
% reliable. The mean and the best plan found so far are re-inserted as samples in every iteration,
% so the best plan cannot be lost. The standard deviation is floored at $0.1\,\bm{\sigma}_0$, so
% the search does not collapse within its $I$ iterations. And the first knot of every sample is
% fixed to the residual that was just executed, which keeps the residual continuous from one plan
% to the next. After $I$ iterations, the first $c$ knots of the best plan are executed on the
% actual state, again with the policy in the loop, and the best plan, shifted by $c$ knots,
% becomes the mean of the next search.

Algorithm~\ref{alg:method} gives the full procedure. We use $N = 512$ samples, $I = 8$ iterations,
$N_e = 32$ elites, a horizon of $H = 10$ knots ($1$\,s, $n = 50$ control steps) and a commit of
$c = 1$ knot ($0.1$\,s). Every instant of a clip is thus planned $H / c = 10$ times before it is executed, and the cost of refinement grows linearly with the length of the clip. The output is the simulated trajectory $\bm{x}_{0:T}$ together with the residuals $\bm{\delta}_{0:T-1}$.

% \Cref{alg:method} gives the full procedure. We use $N = 512$ samples, $I = 8$ iterations, $N_e = 32$ elites,
% a horizon of $H = 10$ knots (1\,s, $n = 50$ control steps) and a commit of $c = 1$ knot (0.1\,s). 
% \todo{confirm final defaults}

% \todo{describe the training of a policy on top of our method's output on diverse clips as a natual consequence and a higher-level goal}
% \todo{describe the training method of the 8-clip policy without diving into too much details, provide a formula for the reward}

% From Algorithm 1 on the project page (2026-12-21). Recheck the defaults before submission.
\begin{algorithm}[t]
  \caption{\method}
  \label{alg:method}
  \renewcommand{\algorithmicrequire}{\textbf{Input:}}
  \renewcommand{\algorithmicensure}{\textbf{Output:}}
  \renewcommand{\algorithmiccomment}[1]{\hfill{\color{gray}$\triangleright$ #1}}
  \begin{algorithmic}[1]
    \REQUIRE reference $\bm{g}_{0:T}$, tracking policy $\pi$, initial state $\bm{x}_0$
    \item[\textbf{Parameters:}] $N$ samples, $I$ iterations, $N_e$ elites, horizon $H$,
      commit length $c$, sampling std $\bm{\sigma}_0$, bounds $\bm{b}$
    \ENSURE feasible trajectory $\bm{x}_{0:T}$, residuals $\bm{\delta}_{0:T-1}$
    \STATE $\bm{\mu} \leftarrow \bm{0}$ \COMMENT{residual knots over the horizon}
    \FOR{$t = 0, c, 2c, \dots$ until the clip ends}
      \STATE $\bm{\sigma} \leftarrow \bm{\sigma}_0$,\quad $\bm{k}^\star \leftarrow \bm{\mu}$ \COMMENT{$\bm{k}^\star$: best plan so far}
      \FOR{$i = 1, \dots, I$}
        \STATE Sample $\bm{k}^1, \dots, \bm{k}^N \sim \mathcal{N}(\bm{\mu}, \bm{\sigma}^2)$, clamp to $\pm\bm{b}$
        \STATE $\bm{k}^1 \leftarrow \bm{\mu}$,\quad $\bm{k}^2 \leftarrow \bm{k}^\star$ \COMMENT{never lose the best}
        \STATE $\bm{\delta}^j \leftarrow$ interpolate the knots $\bm{k}^j$
        \STATE Start all $N$ rollouts at the current state: $\hat{\bm{x}}^j_t \leftarrow \bm{x}_t$
        \FOR{$s = t, \dots, t+H-1$, all $j$ in parallel}
          \STATE $\bm{u}^j_s \leftarrow \pi(\hat{\bm{o}}^j_s, \bm{g}_{s}) + \bm{\delta}^j_s$ \COMMENT{policy in loop}
          \STATE $\hat{\bm{x}}^j_{s+1} \leftarrow f(\hat{\bm{x}}^j_s, \bm{u}^j_s)$ \COMMENT{simulate}
        \ENDFOR
        \STATE $J^j \leftarrow$ cost of rollout $j$
        \STATE $\bm{k}^\star \leftarrow$ sample with the lowest cost
        \STATE $\bm{\mu}, \bm{\sigma} \leftarrow$ mean, std of the $N_e$ elites (lowest cost)
        \STATE $\bm{\sigma} \leftarrow \max(\bm{\sigma},\; 0.1\,\bm{\sigma}_0)$ \COMMENT{keep exploring}
      \ENDFOR
      \STATE $\bm{x}_{t+c} \leftarrow$ execute the first $c$ knots of $\bm{k}^\star$ from $\bm{x}_t$
      \STATE $\bm{\mu} \leftarrow \bm{k}^\star$ shifted by $c$ knots, last knots repeated %\COMMENT{warm start}
    \ENDFOR
  \end{algorithmic}
\end{algorithm}

\subsection{Learning a multi-clip loco-manipulation policy from the refined motions}
\label{sec:rl}
For every human motion clip, PPATO finds a trajectory of robot and object that is consistent with the physics of the simulator. Still, as with all the trajectory optimization method, each success is individual and does not transfer. Therefore, it is our higher-level goal that trains a single policy that performs many interactions reactively. Refined motions are the natural input to this step, and its physical feasibility provides a higher quality reference that lowers the difficulty for policy learning.
% Every frame of a refined reference is a state that the robot has actually reached together with
% the object, so a reward that asks for the reference robot pose and the reference object pose at
% the same time can be satisfied at every frame. 
% On a kinematic reference the two demands can
% conflict, and the learner must then discover how to deviate from the reference before it can
% move the object~\citep{dhedin2026dynaretarget}.

We adopt the object-aware motion-tracking formulation of
DynaRetarget~\citep{dhedin2026dynaretarget}, which builds on
BeyondMimic~\citep{liao2025beyondmimic}, and train one policy $\pi_{\mathrm{LM}}$ on $M$ refined clips jointly with PPO~\citep{schulman2017ppo}. Each episode draws a clip and a start frame, and frames at which earlier episodes failed are drawn more often. The policy observes the proprioception of the robot, the current frame of the reference, and the pose of the object
together with its error with respect to the reference, expressed in the frame of the torso; it is
not told which clip it tracks. Its action $\bm{a}_t$ is a residual on the reference joint angles,
$\bm{u}_t = \bar{\bm{\theta}}_t + \bm{\alpha} \odot \bm{a}_t$, with a fixed scale $\bm{\alpha}$
per joint. The reward is a sum of bounded tracking terms,
\begin{equation}
  r_t = \sum_{i \in \mathcal{B} \cup \mathcal{O}} w_i \exp\!\big( -\kappa_i \, e_{i,t}^2 \big)
        + w_{\mathrm{c}} \, r^{\mathrm{con}}_t - r^{\mathrm{reg}}_t ,
  \label{eq:reward}
\end{equation}
where $e_{i,t}$ is the tracking error of quantity $i$ at step $t$. The robot set $\mathcal{B}$
contains the position and orientation of the torso, the positions, orientations and linear and
angular velocities of the tracked bodies, and the joint angles; the object set $\mathcal{O}$
contains the position, orientation and linear and angular velocity of the object. The contact
term $r^{\mathrm{con}}_t$ rewards each hand for matching the contact state of the reference and
discounts contact forces above $10$\,N, and $r^{\mathrm{reg}}_t$ penalizes the action rate,
joint-limit violations and self-collisions. An episode ends early when the torso or an
end-effector departs from the reference by more than a threshold; there is no termination on the
object. The mass and friction of the object are randomized, robot and object are pushed at
random times, and the critic additionally receives the velocity of the object and the contact
forces at the hands. 

% All coefficients and randomization ranges are listed in
% Appendix~\ref{app:rl}. Because the procedure does not depend on how the references were
% produced, we apply it unchanged to references from different refinement methods and compare the
% resulting policies (Section~\ref{sec:exp-rl}).

\section{Experiments}
\label{sec:experiments}
We evaluate \method{} on box-carrying and diverse-object clips with a Unitree G1 under realistic PD-controller gains and torque limits, and ask four questions.
(\textbf{Q1}) Does \method{} produce trajectories that track the reference object and body more closely than existing physics-based retargeting methods?
(\textbf{Q2}) How much does the tracking-policy prior contribute, and does the result depend on the choice of prior?
(\textbf{Q3}) How much GPU compute does \method{} require per second of motion, and how does quality change as the sample budget shrinks?
(\textbf{Q4}) Does training on \method{} trajectories yield a better loco-manipulation policy?

\subsection{Setup}
\label{sec:exp-setup}

\paragraph{Robot, simulator, and prior}
All experiments use a Unitree G1 humanoid with 29 actuated joints and rigid rubber hands, simulated in
MuJoCo Warp~\citep{mujocowarp} with PD joint control. \method{} runs with realistic gains and the torque limits
of the physical robot. This is not the default for SPIDER and GRASP, whose released settings use stiff
gains ($k_p = 500$) without torque limits and command torques the hardware cannot produce; we therefore
also evaluate them with realistic gains and torque limits (Section~\ref{sec:exp-main}). Gains and time
steps of all methods are listed in Appendix. Unless stated otherwise (Section~\ref{sec:exp-prior}), \method{}
uses a SuperMimic policy~\citep{liao2026supermimic} trained on the object-free motions of
BONES-SEED~\citep{bonesseed} as its prior, kept frozen across all clips and objects.

\paragraph{Datasets}
We evaluate on two motion datasets. (1)~The \emph{DynaRetarget benchmark}: the 312 clips of OMOMO~\citep{li2023omomo} in which a person carries a large box, retargeted with OmniRetarget~\citep{yang2025omniretarget}. A clip is 6\,s long on average. DynaRetarget~\citep{dhedin2026dynaretarget} reports results on 285 of these clips but does not say which, so we evaluate on all 312. (2)~\emph{HiPHI}~\citep{ji2026hiphi}: a dataset of 7,025 motions with 40 objects, including tables, chairs, boxes, step stools and trash bins, which we retarget with GMR~\citep{araujo2025gmr}. For computational reasons we randomly sample up to two clips for each of the 40 objects, which gives 77 clips. A clip is about 60\,s long, and from the middle on the person mostly repeats the motion from its beginning, so we use only the first 20\,s of each clip. Because running SPIDER and GRASP on all of these clips is computationally prohibitive (\cref{sec:exp-efficiency}), we also report results on nested random subsets: 75 and 10 clips of the DynaRetarget benchmark, and 12 and 6 clips of HiPHI.

\paragraph{Baselines}
We compare \method{} against three sampling-based physics retargeting methods. Our main baseline is DynaRetarget~\citep{dhedin2026dynaretarget}, which we re-implemented and run with the same realistic gains and torque limits as \method{}, on every clip. For SPIDER~\citep{pan2025spider} and GRASP~\citep{liu2026grasp} we use the official code releases. Both use stiff joint gains without torque limits by default, which simplifies balance but is physically unrealizable: commanded torques violate the G1's hardware limits in 62\,\% of frames for SPIDER and 99.5\,\% for GRASP. We therefore evaluate them both in their released stiff-gain configurations and under realistic gains with torque limits, on the subsets they can afford. In the realistic setting, we tune their sampling noise over three clips per method (partially overlapping the evaluation set) and apply the best-performing scale factor ($3\times$). All results use a single random seed.

\paragraph{Metrics}
A clip counts as a \emph{success} if the object stays within 10\,cm and $25^\circ$ of its reference pose on average over the trajectory; falls are not penalized separately in this criterion, though we record fall counts explicitly when ablating the prior (\cref{sec:exp-prior}). \emph{Object error} measures the time-averaged position (cm) and orientation (deg) error of the object relative to its reference. In cross-method comparisons where dropped objects can roll or slide meters away (\cref{tab:main,tab:hiphi}), we report the median across clips so extreme outliers do not dominate; in controlled benchmark ablations (\cref{tab:priors,tab:efficiency}), we report the mean. Finally, \emph{MPKPE} denotes the Mean Per-Keypoint Position Error (cm) across all 30 robot bodies with respect to the kinematic reference, averaged over time and clips.

\subsection{Comparison with physics-based retargeting (Q1)}
\label{sec:exp-main}

\paragraph{Box carrying}
\Cref{tab:main} reports the DynaRetarget benchmark. On all 312 clips, \method{} achieves an 87.2\,\% success rate compared to 82.7\,\% for DynaRetarget. The larger advantage lies in precision: \method{} cuts the median object error by more than half, from 3.9\,cm and $8.7^\circ$ to 1.6\,cm and $4.0^\circ$, while keeping the robot substantially closer to the reference body motion (3.5\,cm vs.\ 5.9\,cm MPKPE). Because the frozen policy tracks the body in closed loop inside every rollout, the search does not need to trade posture fidelity against object manipulation.

SPIDER is too expensive to run on every clip (\cref{sec:exp-efficiency}), so we compare with it on a random subset of 75 clips. With its released stiff gains, SPIDER solves 72.0\,\% of them, fewer than \method{}, which achieves 84.0\,\%) with realistic gains. It also depends on these gains: once realistic gains and torque limits are enforced, it collapses to 5.3\,\%, as the optimizer can no longer keep the robot upright. \method{} never has to find balance by sampling, and loses no clip to a fall on the benchmark.

\begin{table}[t]
  \centering
  \caption{Results on DynaRetarget benchmark (large-box clips of OMOMO). Top: the 75-clip subset on which
    SPIDER was run. Bottom: all 312 clips. Obj.\ reports the \emph{median} object error across clips; MPKPE
    is the mean position error over all 30 robot bodies. Stiff: released gains without torque limits.
    Realistic: realistic gains with torque limits. $^\dagger$Our re-implementation. $^\ddagger$Public code.
    $^\ast$Sampling noise $\times 3$.}
  \label{tab:main}
  \footnotesize
  \setlength{\tabcolsep}{3.5pt}
  \begin{tabular}{c l l ccc}
    \toprule
    & & & Succ. & Obj. & MPKPE \\
    Clips & Method & Gains & (\%)\,$\uparrow$ & (cm/deg)\,$\downarrow$ & (cm)\,$\downarrow$ \\
    \midrule
    \multirow{4}{*}{75}
      % & DynaRetarget$^\dagger$ & realistic & \textbf{85.3} & 4.0 / 9.5 & 6.0 \\
      & SPIDER$^\ddagger$ & stiff & 72.0 & 4.2 / 5.8 & 5.5 \\
      & SPIDER$^{\ddagger\ast}$ & realistic & 5.3 & 32.0 / 24.5 & 22.0 \\
      & \textbf{\method{} (ours)} & realistic & \textbf{84.0} & \textbf{1.4 / 3.8} & \textbf{3.5} \\
    \midrule
    \multirow{2}{*}{312}
      & DynaRetarget$^\dagger$ & realistic & 82.7 & 3.9 / 8.7 & 5.9 \\
      & \textbf{\method{} (ours)} & realistic & \textbf{87.2} & \textbf{1.6 / 4.0} & \textbf{3.5} \\
    \bottomrule
  \end{tabular}
\end{table}

\begin{table}[t]
  \centering
  \caption{Results on HiPHI, first 20\,s of 77 clips across 40 objects. Columns and markers as in
    \cref{tab:main}.}
  \label{tab:hiphi}
  \footnotesize
  \setlength{\tabcolsep}{3.5pt}
  \begin{tabular}{c l l ccc}
    \toprule
    & & & Succ. & Obj. & MPKPE \\
    Clips & Method & Gains & (\%)\,$\uparrow$ & (cm/deg)\,$\downarrow$ & (cm)\,$\downarrow$ \\
    \midrule
    \multirow{3}{*}{77}
      & DynaRetarget$^\dagger$ & realistic & 46.7 & 6.5 / 15.5 & 7.4 \\
      & SPIDER$^\ddagger$ & stiff & 41.6 & 24.6 / 18.4 & 4.1 \\
      & \textbf{\method{} (ours)} & realistic & \textbf{53.2} & \textbf{4.4 / 7.6} & \textbf{2.9} \\
    \bottomrule
  \end{tabular}
  % \vspace*{-0.1in}
\end{table}

\begin{table}[t]
  \centering
  \caption{Results on small subsets for the most expensive runs. GRASP
    uses its public code. Markers as in \cref{tab:main}.}
  \label{tab:small}
  \footnotesize
  \setlength{\tabcolsep}{4pt}
  \begin{tabular}{l l l c}
    \toprule
    Subset & Method & Gains & Solved\,$\uparrow$ \\
    \midrule
    \multirow{4}{*}{\shortstack[l]{DynaR.\ bench.\\(10 clips)}}
      & DynaRetarget$^\dagger$ & realistic & 8 \\
      & GRASP & stiff & 7 \\
      & GRASP$^\ast$ & realistic & 1 \\
      & \textbf{\method{} (ours)} & realistic & \textbf{9} \\
    \midrule
    \multirow{3}{*}{\shortstack[l]{HiPHI\\(12 clips)}}
      & DynaRetarget$^\dagger$ & realistic & \textbf{5} \\
      & SPIDER$^{\ddagger\ast}$ & realistic & 1 \\
      & \textbf{\method{} (ours)} & realistic & \textbf{5} \\
    \midrule
    \multirow{4}{*}{\shortstack[l]{HiPHI\\(6 clips)}}
      & DynaRetarget$^\dagger$ & realistic & \textbf{2} \\
      & GRASP & stiff & 0 \\
      & GRASP$^\ast$ & realistic & 0 \\
      & \textbf{\method{} (ours)} & realistic & \textbf{2} \\
    \bottomrule
  \end{tabular}
\end{table}

\paragraph{Diverse objects and long horizons}
HiPHI (\cref{tab:hiphi}) is substantially harder due to its longer horizons and diverse object geometries, and a single drop usually fails the clip. \method{} achieves 41 success out of the total 77 clips (53.2\,\%), 6.5 percentage higher than DynaRetarget, and both outperform SPIDER even with its stiff gains (41.6\,\%, $p = 0.02$ vs.\ \method{}). \method{} again tracks most precisely, with a median object error of 4.4\,cm and $7.6^\circ$ compared to 6.5\,cm and $15.5^\circ$ for DynaRetarget, and less than half its MPKPE (2.9\,cm vs.\ 7.4\,cm). Many of DynaRetarget's successes lie close to the 10\,cm / $25^\circ$ boundary: on the 66 clips that cannot be passed by leaving the object at its start pose, a stricter threshold of 5\,cm and $15^\circ$, which we chose post hoc, leaves \method{} with 29 successes and DynaRetarget with 17.
% (\cref{app:hiphi}).

\paragraph{Expensive baselines on small subsets}
GRASP needs about 33 times the compute of \method{} (\cref{sec:exp-efficiency}), and SPIDER with realistic gains rarely succeeds, so we ran them only on the small subsets of \cref{tab:small}. The pattern of the larger runs repeats. On 10 benchmark clips GRASP solves 7 with stiff gains and 1 with realistic gains, against 9 for \method{}. On HiPHI, SPIDER with realistic gains solves 1 of 12 clips and GRASP none of 6 with either gains, where \method{} and DynaRetarget solve 5 and 2. These subsets are too small to rank \method{} against DynaRetarget, and four of the six HiPHI clips are solved by no method.

\paragraph{Failure cases}
\method{}'s failures are characteristically bimodal: when a grasp misses or slips, the policy continues tracking the body motion without the object, and the receding-horizon search rarely recovers a lost grasp. Consequently, dropped objects that roll away (such as balls) inflate \method{}'s \emph{mean} object position error on HiPHI relative to DynaRetarget (47.2\,cm vs.\ 32.9\,cm), despite its lower median error. Across all methods, none solves the bottle, bucket, or ball clips: rigid rubber hands struggle to cage small curved objects, and solid primitive collision approximations prevent the fingers from reaching inside concave containers such as buckets as humans do.
% \todo{figure with two successes and two failures}

\begin{table}[t]
  \centering
  \caption{Ablation of tracking-policy priors on all 312 DynaRetarget benchmark clips using the Unitree G1 with rubber hands. Obj.\ reports the \emph{mean} object position (cm) and orientation (deg) error, and Falls counts the clips in which the robot falls. $\nabla$-PO is trained by us using its released configuration.}
  \label{tab:priors}
  % \scriptsize
  \footnotesize
  \setlength{\tabcolsep}{3pt}
  \begin{tabular}{l c ccc}
    \toprule
    & Policy alone & \multicolumn{3}{c}{With residual search} \\
    \cmidrule(lr){2-2} \cmidrule(lr){3-5}
    Prior policy
      & Succ.\,(\%)\,$\uparrow$ & Succ.\,(\%)\,$\uparrow$ & Obj.\,(cm/deg)\,$\downarrow$ & Falls\,$\downarrow$ \\
    \midrule
    None (TO alone)   & --  & 59.9 & 15.2 / 23.5 & 48 \\
    \midrule
    w/ SONIC             & 1.3 & 88.5 & 7.1 / 11.5  & 0 \\
    w/ SuperMimic        & 0.6 & 88.5 & 6.7 / 10.7  & 0 \\
    w/ $\nabla$-PO       & 2.2 & \textbf{90.1} & \textbf{4.7 / 9.0} & 0 \\
    % \midrule
    % \method{} prior (ours) & \todo{} & \todo{} & \todo{} & \todo{} \\
    \bottomrule
  \end{tabular}
  \vspace*{-0.1in}
\end{table}

\subsection{The role of the prior (Q2)}
\label{sec:exp-prior}

\Cref{tab:priors} isolates the contribution of the tracking-policy prior across all 312 benchmark clips. Removing the prior reduces the method to direct trajectory optimization over joint targets around the kinematic reference; success drops to 59.9\,\% and the robot falls in 48 of the 312 clips (15.4\,\%), confirming that maintaining balance—rather than grasp discovery alone—bottlenecks whole-body sampling (\cref{sec:problem}). Conversely, rolling out any of the tracking policies without residual search solves at most 2.2\,\% of the clips, as the policies follow the body motion reliably but are unaware of the box. Combining the two eliminates falls completely across all 312 clips and lifts success to 88.5\,\%--90.1\,\%: neither component suffices on its own, as the prior supplies closed-loop balance while the residual search supplies contact.
\begin{table*}[t]
  \centering
  \caption{Downstream PPO tracking policies trained on different reference trajectories (single training seed). Success reports mean $\pm$ standard deviation across the eight clips; $^\dagger$ denotes values reported by \citet{dhedin2026dynaretarget}. Success and object errors are scored against the object trajectory of each
policy's own training reference (own) and against that of the kinematic
reference (kinematic).}
  \label{tab:rl}
  \footnotesize
  \begin{tabular}{lccccccc}
\toprule
 & \multicolumn{2}{c}{Success (\%) $\uparrow$} & MPKPE & \multicolumn{2}{c}{Object Pos. Error (cm) $\downarrow$} & \multicolumn{2}{c}{Object Ori. Error (rad) $\downarrow$} \\
\cmidrule(lr){2-3}\cmidrule(lr){5-6}\cmidrule(lr){7-8}
Reference & own & kinematic & (cm) $\downarrow$ & own & kinematic & own & kinematic \\
\midrule
 \rowcolor{gray!15}
\multicolumn{8}{c}{\emph{One policy per clip, averaged across 8 clips}} \\
Kinematic$^\dagger$    & $79.4 \pm 32.6$ & --              & 3.7  & 12.5 & --   & 0.18 & --   \\
DynaRetarget$^\dagger$ & $97.1 \pm 2.3$  & --              & 3.6  & 8.8  & --   & 0.11 & --   \\
% Kinematic            & $82.4 \pm 32.3$ & $82.4 \pm 32.3$ & 8.2 & 9.1  & 9.1  & 0.17 & 0.17 \\
% DynaRetarget         & $96.7 \pm 2.4$  & $82.3 \pm 31.9$ & 7.3 & 7.0  & 8.3  & 0.10 & 0.16 \\
\textbf{PPATO}       & $\mathbf{97.3 \pm 2.6}$ & $\mathbf{94.7 \pm 7.3}$ & \textbf{2.1} & \textbf{6.5} & \textbf{7.4} & \textbf{0.09} & \textbf{0.13} \\
\midrule
 \rowcolor{gray!15}
\multicolumn{8}{c}{\emph{One policy jointly trained on 8 clips}} \\
Kinematic            &   $55.2 \pm 37.4$           &   $55.2 \pm 37.4$           & 11.5  & 21.2   & 21.2   & 0.31   & 0.31   \\
DynaRetarget         & $81.2 \pm 22.5$ & $65.9 \pm 35.4$ & 9.5 & 10.7 & 11.9 & 0.19 & 0.24 \\
\textbf{PPATO}       & $\mathbf{89.1 \pm 11.2}$ & $\mathbf{86.3 \pm 17.0}$ & \textbf{8.2} & \textbf{9.8} & \textbf{10.6} & \textbf{0.15} & \textbf{0.17} \\
\bottomrule
\end{tabular}
  % \begin{tabular}{lcccc}
  %   \toprule
  %   \textbf{Reference} & \textbf{Success (\%)\,$\uparrow$} & \textbf{MPKPE (cm)\,$\downarrow$} & \textbf{Object Pos.\ Error (cm)\,$\downarrow$} & \textbf{Object Ori.\ Error (rad)\,$\downarrow$} \\
  %   \midrule
  %   \rowcolor{gray!15}
  %   \multicolumn{5}{c}{\textit{One policy per clip, averaged across 8 clips}} \\
  %   Kinematic$^\dagger$   & $79.4 \pm 32.6$ & 3.7 & 12.5 & 0.18 \\ % exact from paper: 79.41 \pm 32.57, 12.50, 0.18
  %   DynaRetarget$^\dagger$ & $97.1 \pm 2.3$  & 3.6 & 8.8  & 0.11 \\ % exact from paper: 97.09 \pm 2.31, 8.81, 0.11
  %   \textbf{\method{}}   & {\boldmath $97.3 \pm 2.6$} & \textbf{2.1} & \textbf{6.5} & \textbf{0.09} \\ % exact: 0.092
  %   \midrule
  %   \rowcolor{gray!15}
  %   \multicolumn{5}{c}{\textit{One policy jointly trained on 8 clips}} \\
  %   %Kinematic            & -- & -- & -- & -- \\
  %   DynaRetarget         & $81.2 \pm 22.5$ & 9.5 & 10.7 & 0.19 \\
  %   \textbf{\method{}}   & {\boldmath $89.1 \pm 11.2$} & \textbf{8.2} & \textbf{9.8} & \textbf{0.15} \\
  %   \bottomrule
  % \end{tabular}
\end{table*}

Furthermore, \method{} is not tied to a single policy architecture. Although SONIC~\citep{luo2025sonic}, SuperMimic~\citep{liao2026supermimic}, and $\nabla$-PO~\citep{lu2026nablapo} differ in model design and training procedure, all three yield comparably high success rates, with $\nabla$-PO achieving the lowest mean object error (4.7\,cm and $9.0^\circ$). Stronger whole-body trackers can therefore be plugged directly into \method{} without modifying the optimization loop.

\begin{table}[t]
  \centering
  % \caption{Compute efficiency and tracking quality on the DynaRetarget benchmark. GPU: seconds of H100 GPU time per
  %   second of motion, measured across 16 clips (one process per GPU, excluding setup). Rel.: GPU cost relative to
  %   our batched default ($512 \times 8$, ten clips planned concurrently). Obj.\ (\emph{mean} error) and Succ.\ are
  %   evaluated on the 75-clip subset, single seed.
  %   $^\dagger$Our re-implementation. $^\ddagger$Public code. $^\S$Released stiff gains without torque limits.
  %   $^\P$Evaluated on the 16 timing clips, where our default solves 16/16 and default DynaRetarget solves 13/16.}
  \caption{Compute efficiency and tracking quality on the DynaRetarget benchmark. GPU: seconds of H100 GPU time per
    second of motion, measured across 16 clips. Rel.: GPU cost relative to our batched default ($512 \times 8$, ten clips planned concurrently). Obj.\ (\emph{mean} error) are
    evaluated on the 75-clip subset.
    $^\dagger$Our re-implementation. $^\ddagger$Public code. $^\S$Released stiff gains without torque limits.
    $^\P$Evaluated on the 16 timing clips, where our default solves 16/16 and default DynaRetarget solves 13/16.}
  \label{tab:efficiency}
  % \scriptsize
  \footnotesize
  \setlength{\tabcolsep}{2.2pt}
  \renewcommand{\arraystretch}{0.95}
  \begin{tabular}{l l ccc}
    \toprule
    & & GPU & & Obj.\ err. \\
    Method & Setting & (s/s)\,$\downarrow$ & Rel. & (cm/deg)\,$\downarrow$  \\
    \midrule
    \multirow{2}{*}{DynaRetarget$^\dagger$}
      & 1024 samples (def.)    & 34.5 & 4.9$\times$ & 7.5 / 14.9   \\
      & 512 samples            & 22.2 & 3.2$\times$ & 10.2 / 16.4  \\
    \midrule
    \multirow{2}{*}{SPIDER$^{\ddagger\S}$}
      & early stop (def.)$^\P$ & 5.1  & 0.7$\times$ & 27.8 / 24.6  \\
      & full optimization      & 45.9 & 6.6$\times$ & 17.8 / 16.3  \\
    \midrule
    \multirow{2}{*}{GRASP$^{\S\P}$}
      & 1000 particles (def.)  & 231  & 33$\times$  & 8.9 / 12.9   \\
      & 500 particles          & 184  & 26$\times$  & 16.0 / 14.2  \\
    \midrule
    \multirow{4}{*}{\method{} (ours)}
      & $512 \times 8$, sequential      & 24.8 & 3.5$\times$ & \textbf{5.1 / 9.1} \\
      & $512 \times 8$, batched (def.)  & 7.0  & 1$\times$   & 6.3 / 11.3         \\
      & $256 \times 8$, batched         & 4.9  & 0.7$\times$ & 8.0 / 13.1          \\
      & $512 \times 4$, batched         & \textbf{3.6} & 0.5$\times$ & 6.6 / 14.0  \\
    \bottomrule
  \end{tabular}
  % \begin{tabular}{l l cccc}
  %   \toprule
  %   & & GPU & & Obj.\ err. & Succ. \\
  %   Method & Setting & (s/s)\,$\downarrow$ & Rel. & (cm/deg)\,$\downarrow$ & (\%)\,$\uparrow$ \\
  %   \midrule
  %   \multirow{2}{*}{DynaRetarget$^\dagger$}
  %     & 1024 samples (def.)    & 34.5 & 4.9$\times$ & 7.5 / 14.9  & 85.3 \\
  %     & 512 samples            & 22.2 & 3.2$\times$ & 10.2 / 16.4 & 74.7 \\
  %   \midrule
  %   \multirow{2}{*}{SPIDER$^{\ddagger\S}$}
  %     & early stop (def.)$^\P$ & 5.1  & 0.7$\times$ & 27.8 / 24.6 & 43.8 \\
  %     & full optimization      & 45.9 & 6.6$\times$ & 17.8 / 16.3 & 72.0 \\
  %   \midrule
  %   \multirow{2}{*}{GRASP$^{\S\P}$}
  %     & 1000 particles (def.)  & 231  & 33$\times$  & 8.9 / 12.9  & 81.2 \\
  %     & 500 particles          & 184  & 26$\times$  & 16.0 / 14.2 & 62.5 \\
  %   \midrule
  %   \multirow{4}{*}{\method{} (ours)}
  %     & $512 \times 8$, sequential      & 24.8 & 3.5$\times$ & \textbf{5.1 / 9.1} & \textbf{86.7} \\
  %     & $512 \times 8$, batched (def.)  & 7.0  & 1$\times$   & 6.3 / 11.3         & 84.0 \\
  %     & $256 \times 8$, batched         & 4.9  & 0.7$\times$ & 8.0 / 13.1         & 84.0 \\
  %     & $512 \times 4$, batched         & \textbf{3.6} & 0.5$\times$ & 6.6 / 14.0 & 81.3 \\
  %   \bottomrule
  % \end{tabular}
\end{table}

\subsection{Efficiency (Q3)}
\label{sec:exp-efficiency}

\Cref{tab:efficiency} compares trajectory quality against wall-clock GPU time per second of motion on a single H100. Planning one clip at a time, \method{} requires 24.8\,s/s—$1.4\times$ faster than default DynaRetarget (34.5\,s/s) and comparable in cost to DynaRetarget with half the samples (22.2\,s/s), which loses 10.6 percentage points of success. Moreover, because both policy inference and simulator rollouts vectorize across clips, \method{} can plan ten clips concurrently on one single GPU. Cross-clip batching lowers the cost to 7.0\,s/s—a $4.9\times$ speedup over default DynaRetarget and $33\times$ over GRASP (231\,s/s).

\method{} also degrades gracefully under tighter compute budgets: halving either the sample count ($256 \times 8$) or the optimization iterations ($512 \times 4$) reduces cost further to 4.9\,s/s and 3.6\,s/s ($9.6\times$ faster than default DynaRetarget) while maintaining 84.0\,\% and 81.3\,\% success, respectively. Among the baselines, only SPIDER's default early-stopping configuration (5.1\,s/s) approaches these speeds, but it relies on unrealizable stiff gains and solves just 43.8\,\% of its clips.

\subsection{Refined motions as training data (Q4)}
\label{sec:exp-rl}

Finally, we test whether \method{}'s refined trajectories provide better supervision for downstream reinforcement learning (\cref{sec:rl}). Using an identical PPO pipeline, we train closed-loop tracking policies on eight box-carrying clips supervised by three reference sources: raw kinematic retargeting, DynaRetarget trajectories, and \method{} trajectories. Each policy is evaluated over 1{,}024 episodes per clip; an episode succeeds if no termination is triggered and the object remains within 25\,cm and 0.8\,rad of its reference pose at every step.

\Cref{tab:rl} reports the mean and standard deviation across the eight clips. When training a separate specialist policy per clip, both physics-refined references yield near-ceiling tracking (97.3\,\% for \method{} and 97.1\,\% for DynaRetarget), far above raw kinematic references (79.4\,\%), with \method{} achieving lower object error. The difference becomes pronounced when a single multi-clip policy must learn all eight clips jointly: \method{} reaches $89.1 \pm 11.2\,\%$ success compared to $81.2 \pm 22.5\,\%$ for DynaRetarget, cutting clip-to-clip variance in half while reducing both body (MPKPE) and object tracking errors. We attribute this gain to the closer physical agreement between \method{}'s robot and object trajectories (\cref{tab:main}), which gives a single generalist policy fewer conflicting tracking targets to reconcile.
\section{Limitations}
\label{sec:limitations}
% once the kineamtic retargeting method fails the tracking policy outputs a bad tracking and the sampler can't recover
% \todo{needs a pretrained tracker; higher joint error and jerk; no recovery from a missed grasp; simulation only}
The success of trajectory optimization, PPATO included, is individual at clip level. It is not yet a general policy that handles humanoid-object manipulation. Therefore, there is always a higher level goal of training a policy across clips. We've demonstrated that PPATO enables training a better multi-clip manipulation policy by providing physically feasible reference as training data. However, the scope of the training is limited at present and should be extended in the future.

\section{Conclusion}
\label{sec:conclusion}
% \todo{conclusion}
% Retargeting human demonstrations into physically feasible humanoid loco-manipulation is hard for sampling-based trajectory optimization. 
We presented PPATO, a method that achieves physics-based motion retargeting by using a pretrained whole-body tracking policy as a prior. The policy provides a balanced robot posture as a good initialization for the searching, so a receding-horizon search over residual actions can concentrate on moving the object. In our experiments, PPATO attains higher success rates than existing methods, and downstream PPO policies trained on its trajectories match or exceed those trained on DynaRetarget references. Because the prior removes most of the per-clip search effort and the output is a physically consistent rollout, PPATO is a promising scalable source of references for training general loco-manipulation policies. Currently we train policies on at most eight clips, and leave large-scale reinforcement learning of a general policy to future work.

% ICML-only statements (AI disclosure, impact) are left out here: sections/statements.tex.
\section*{Acknowledgements}
% \todo{acknowledgements}
Jens Beißwenger was supported by the German Research Foundation (DFG) through the SFB 1233, Robust Vision: Inference Principles and Neural Mechanisms, project number: 276693517.
WielandBrendel acknowledges financial support via an Emmy Noether Grant funded by the German Research Foundation (DFG) under grant no. BR 6382/1-1, via the Federal Ministry of Research, Technology and Space of Germany (BMFTR, formerly BMBF) under grant no. 01IS24085C (OPENHAFM) and the German Research Foundation (DFG) through the SFB 1233, Robust Vision: Inference Principles and Neural Mechanisms, TP A2, project number: 276693517. WB is a member of the Machine Learning Cluster of Excellence, EXC number 2064/1 – Project number 390727645. This research utilized compute resources at the Tübingen Machine Learning Cloud, DFG FKZ INST 37/1057-1 FUGG.

\bibliographystyle{plainnat}
\bibliography{references}

% \clearpage
% \appendix
% \section{Additional Details}
% \input{sections/appendix}

% \newpage
% \appendix
% \onecolumn
% \input{sections/appendix}

\end{document}